\documentclass[runningheads]{llncs}

\usepackage{eccv}

\usepackage{xurl}
\usepackage{eccvabbrv}
\usepackage{graphicx}
\usepackage{booktabs}
\usepackage{float}
\IfFileExists{axessibility.sty}{\usepackage[accsupp]{axessibility}}{}

\newcommand{\mstd}[2]{\shortstack{#1\\[-2.2pt]\tiny$\pm$#2}}
\newcommand{\mstdinline}[2]{\ensuremath{#1\,\pm\,#2}}

\usepackage{hyperref}

\IfFileExists{orcidlink.sty}{\usepackage{orcidlink}}{}

\newcommand{\newacronym}[3]{%
  \expandafter\gdef\csname gls@#1\endcsname{#2}%
  \expandafter\gdef\csname Gls@#1\endcsname{#2}%
}
\newcommand{\gls}[1]{\csname gls@#1\endcsname}
\newcommand{\Gls}[1]{\csname Gls@#1\endcsname}

\title{Data-Efficient Attribute Classification for Wildlife Re-Identification with Vision Foundation Models}
\titlerunning{Data-Efficient Wildlife Attribute Classification}

\author{%
Ankit Kumar Upadhyay\inst{1} \and
Fedor Zolotarev\inst{2} \and
Ekaterina Nepovinnykh\inst{3} \and
David Kimiti\inst{4} \and
Martha Fischer\inst{5} \and
Daniel Rubenstein\inst{6} \and
Charles V. Stewart\inst{1}}
\authorrunning{A.~K. Upadhyay et al.}

\institute{%
Rensselaer Polytechnic Institute, Troy, NY, USA\\
\email{upadha2@rpi.edu}
\and
University of Helsinki, Helsinki, Finland
\and
LUT University, Lappeenranta, Finland
\and
Grevy's Zebra Trust, Nairobi, Kenya
\and
Saint Louis Zoo, St. Louis, MO, USA
\and
Princeton University, Princeton, NJ, USA}

\newacronym{re-ID}{re-ID}{re-identification}
\newacronym{CA}{CA}{census annotation}
\newacronym{VP}{VP}{viewpoint}
\newacronym{GZGC}{GZGC}{Great Zebra and Giraffe Count}
\newacronym{L}{L}{left}
\newacronym{R}{R}{right}
\newacronym{O}{O}{other}
\newacronym{B}{B}{back}
\newacronym{WS}{WS}{whale shark}
\newacronym{GZ}{GZ}{Grevy's zebra}
\newacronym{PZ}{PZ}{plains zebra}
\newacronym{MG}{MG}{Masai giraffe}
\newacronym{ST}{ST}{sea turtle}

\begin{document}
\maketitle

\begin{abstract}
Photographic re-identification (re-ID) supports wildlife censuses by matching
individuals across images, but upstream classifiers must first determine which
detections are usable. Viewpoint (VP) classification groups detections by the
visible side so that only same-side annotations are compared. Census-annotation
(CA) classification retains annotations whose identifying region is visible,
sharp, and unoccluded enough for reliable matching. Conventional pipelines
train a separate convolutional network for each task and species, requiring
labelled data and GPU retraining. We instead use SAM\,3 and a frozen DINOv3
vision transformer to embed each animal and fit only a lightweight CPU
classifier. We compare full crops with background-masked crops. Across eight
species, seven public datasets, and 13 task settings, our approach reaches
within 0.03 of full-data macro F1 using 66--1{,}560 annotations; six of nine
terrestrial settings require at most 286. At a shared performance target, when
both approaches use the same masked or unmasked crops, it requires fewer
annotations than fine-tuned CNNs in 10 of 13
settings, ties in two, and requires more in one. Its full-data F1 is higher in
eight of nine terrestrial settings and remains within 0.03 of the CNN in all
four aquatic settings. Under matched source--target preprocessing, masked
pipelines score numerically higher in all three zero-shot tests, but the
difference ranges from 0.007 F1 for same-species dataset transfer to 0.257 when
both dataset and species change; cross-event and cross-county CA transfer
scores 0.864 versus 0.835 macro F1. Frozen foundation features are thus a
data-efficient alternative to end-to-end CNN fine-tuning, while the choice
between masked and unmasked inputs should be made using validation data.
\end{abstract}

\section{Introduction}
\label{sec:intro}

Non-invasive photographic \gls{re-ID} of individual animals has become
central to wildlife monitoring, supporting population censusing, movement
ecology, and behavioral studies without the costs of physical
tagging~\cite{tuia2022perspectives,schneider2019past}. Multi-species embedding
models such as MiewID~\cite{otarashvili2024miewid} and
MegaDescriptor~\cite{cermak2024wildlifedatasets} have broadened the reach of
photographic \gls{re-ID} by training across dozens of species simultaneously,
often generalising to new species with minimal fine-tuning. However, identity
matching is only the final stage of a multi-step pipeline. Before an annotation
reaches a matcher, attribute classifiers must determine whether it is suitable
for matching. Here, an annotation denotes one detected animal instance; an
image may contain several annotations. Two attributes are critical in
census-oriented pipelines~\cite{parham2017animal,sundaresan2025adapting,upadhyay2025mavric}:

\begin{itemize}
  \item \textbf{Viewpoint (VP) classification} groups detections into
  same-view pools. For bilaterally patterned species such as zebras and
  giraffes, opposite flanks carry different markings; a left-side annotation
  therefore cannot be reliably matched to a right-side annotation of the same
  individual~\cite{parham2017animal}.

  \item \textbf{Census-annotation (\gls{CA}) classification} determines whether
  an annotation qualifies as a census annotation. A qualifying annotation
  (\gls{CA}$+$) must show a standardized portion of the animal's identifying
  pattern region that is visible, sharp, and unoccluded, such that it can be
  reliably matched against \emph{any} other \gls{CA}$+$ annotation of the same
  individual from the same viewpoint; an annotation that fails this test is
  \gls{CA}$-$. This requirement is important for population estimation using
  census statistics such as the Lincoln--Petersen index. For zebras (Grevy's and
  plains), a qualifying annotation must show the flank from the hip through the
  shoulder chevron, visible and in focus. Annotations showing only the hip or
  only the chevron cannot be matched to each other and therefore do not qualify
  as census annotations. Filtering non-\gls{CA} annotations reduces both false positives
  and false negatives in downstream identity matching, in turn reducing bias
  in population estimates~\cite{parham2017animal,sundaresan2025adapting}.
\end{itemize}

The two decisions rely on different visual evidence. Viewpoint is primarily a
pose decision, whereas \gls{CA} status also depends on whether a
species-specific identifying region is complete, sharp, and unoccluded. A
\gls{CA} label is therefore an operational judgement defined by a particular
census protocol, not a universal measure of photographic quality; the examples
above state the protocol used for the three ungulate species in this study.

We target these two upstream decisions rather than replacing the downstream
identity matcher. Existing census pipelines train dedicated neural classifiers;
for example, the workflow in~\cite{upadhyay2025mavric} uses
EfficientNet-B4 for viewpoint and ResNet-50 for \gls{CA}. Adapting such models
to a new species or deployment requires task-specific labels and end-to-end GPU
optimisation. This recurring cost is a practical bottleneck where species,
regions, and imaging protocols vary and GPU access may be limited.

We test whether frozen vision-foundation features can support these decisions
with fewer labels. Our approach uses SAM\,3~\cite{carion2025sam3} to segment the
animals, a frozen DINOv3 model~\cite{simeoni2025dinov3} to encode each masked or
unmasked annotation crop, and a lightweight attribute classifier. SAM\,3 and
DINOv3 use a GPU in our implementation, but the backbone is not fine-tuned;
after one-time feature extraction, each species-specific classifier is fitted on CPU.

We evaluate our approach across 13 task settings covering eight species
spanning terrestrial and aquatic taxa in seven public datasets. Twelve training
fractions and five folds measure label efficiency relative to the full training
pool. We compare it directly with
ImageNet-pretrained EfficientNet-B4 viewpoint and ResNet-50 \gls{CA}
classifiers on the same SAM-matched detections and data splits, and evaluate
zero-shot transfer across events, counties, datasets, and species.

\subsection{Contributions}
\label{sec:contributions}

Our main contributions are:
\begin{enumerate}
  \item A \textbf{modular pipeline} combining SAM\,3 segmentation, frozen
  DINOv3 embeddings, and lightweight attribute classifiers. New imagery is
  encoded once; for each input variant, only a feature standardizer and
  lightweight classifier are fitted on CPU, without fine-tuning the visual
  backbone.

  \item A \textbf{systematic data-efficiency analysis} across eight species,
  seven public datasets, 13 task settings, 12 training fractions, and five
  folds. Our approach reaches within 0.03 of its full-training macro F1 with
  66--1{,}560 labels. When both approaches use the same masked or unmasked
  crops, it reaches a shared target with fewer labels in
  10 of 13 settings, ties the CNN in two, and requires more labels in one. Its
  full-data F1 is higher in eight of nine terrestrial settings and remains
  within 0.03 of EfficientNet-B4 in all four aquatic settings.

  \item A \textbf{study of background masking across domains and taxa}. With
  matched source--target preprocessing, masked pipelines are
  0.029 F1 higher for cross-event and cross-county \gls{CA}, comparable for
  same-species dataset transfer (a 0.007 difference), and 0.257 higher when
  both dataset and zebra species change. All four aquatic tasks instead favor
  unmasked inputs. Because the transfer settings also change other visual
  cues, these results motivate validation rather than a universal masking rule.
  \item A \textbf{public implementation} of the feature-extraction and classifier code together with the fold splits used in all experiments, available at \url{https://github.com/AnkitKUpadhyay/data-efficient-reid-module}.
\end{enumerate}

\section{Related Work}
\label{sec:background}

Animal \gls{re-ID} has progressed from hand-crafted local features such as
HotSpotter~\cite{crall2013hotspotter} to learned multi-species embedding models.
The WildlifeDatasets study introduces MegaDescriptor and reports stronger
retrieval than generic CLIP~\cite{radford2021clip} and DINOv2 across 29
datasets~\cite{cermak2024wildlifedatasets}. MiewID extends multi-species coverage
to approximately 90 species~\cite{otarashvili2024miewid}; WildFusion combines
global and local similarities~\cite{cermak2024wildfusion}; and
WildlifeReID-10k provides more than 10{,}000 individuals with time- and
similarity-aware splits~\cite{adam2025wildlifer10k}. PAW-ViT and CARE further
address pose variation~\cite{neto2026pawvit,wu2026care}. These methods improve
the identity-matching stage.

CNN-based census systems classify viewpoint and photographic
quality~\cite{parham2017animal}. DenseNet has also been used for viewpoint and
census-annotation filtering~\cite{sundaresan2025adapting}. We adopt the
baselines from a recent multiview census pipeline~\cite{upadhyay2025mavric}.
It uses EfficientNet-B4 for viewpoint~\cite{tan2019efficientnet} and ResNet-50
for annotation suitability~\cite{he2016resnet}.
We compare them with frozen features on matched annotations and splits.

Broader platforms such as TrapTagger~\cite{traptagger} combine detection,
species classification, assisted identification, and data management. We ask a
narrower question: how to adapt upstream viewpoint and census-annotation
classifiers with limited labels, rather than replacing a complete wildlife-data
system or identity matcher.

BioCLIP learns representations for biological classification
~\cite{stevens2024bioclip}, while DINOv2~\cite{oquab2024dinov2} and
DINOv3~\cite{simeoni2025dinov3} learn broadly transferable visual features.
Fitting a lightweight classifier to frozen features is standard linear or
shallow probing~\cite{oquab2024dinov2,simeoni2025dinov3}. We instead contribute
a systematic study of label requirements and background masking for the
census-specific viewpoint and annotation-suitability decisions. We use DINOv3
because these are pose- and visibility-level rather than taxonomic decisions;
a controlled comparison of frozen backbones remains future work.

The Segment Anything family provides object-level spatial priors.
SAM~\cite{kirillov2023sam} and SAM\,2~\cite{ravi2024sam2} accept visual prompts;
SAM\,3 retrieves all instances matching a noun phrase
~\cite{carion2025sam3}. We use it to form one masked or unmasked crop per animal.

Wildlife recognition is affected by geographic domain shift
~\cite{beery2018recognition} and long-tailed training distributions
~\cite{cunha2023longtail}. Backgrounds further create a trade-off: they can
carry predictive signal, but classifiers may rely on correlations that fail
out of distribution~\cite{xiao2021background}. Prior work on fine-grained
classification shows that foreground masking can improve robustness to novel
backgrounds~\cite{aniraj2023masking}. These findings motivate our masked and
unmasked comparison, but do not imply that background should always be removed.
Our approach still requires task labels; we measure how many are needed with a
frozen representation and whether masking helps across domains and species.

\section{Proposed Pipeline}
\label{sec:pipeline}

\begin{figure}[t]
\centering
\includegraphics[width=\textwidth, trim=0 20 0 20, clip]{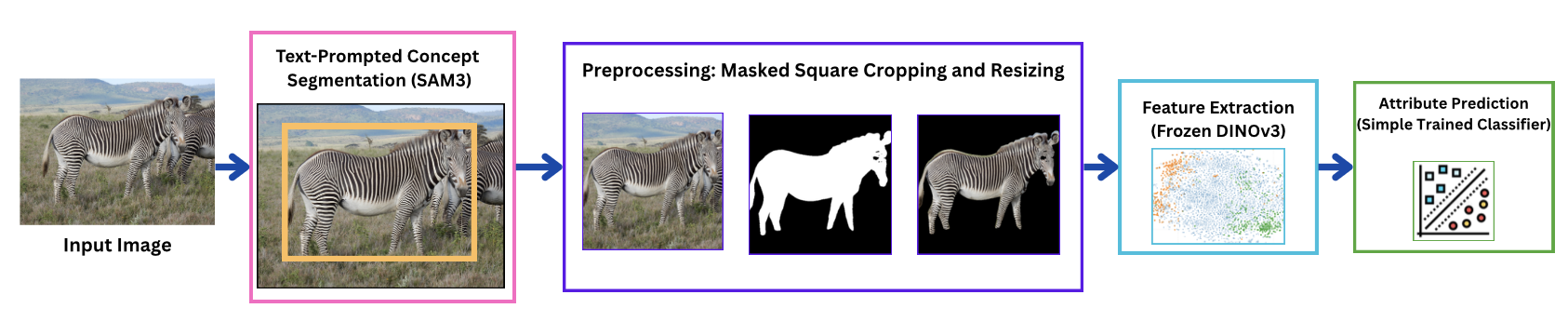}
\caption{Proposed inference pipeline. SAM\,3 detects and segments instances of
a prompted species. A frozen DINOv3 ViT encodes each square crop; the figure
shows the masked variant, while the unmasked variant retains all crop pixels. A
lightweight classifier predicts viewpoint or census-annotation status from the
CLS embedding.}
\label{fig:pipeline}
\end{figure}

The pipeline produces one attribute prediction per animal annotation through
text-prompted instance segmentation, frozen feature extraction, and lightweight
classification (Fig.~\ref{fig:pipeline}). For a new species, task, or
deployment, the new images are segmented and encoded once; SAM\,3 and DINOv3
remain unchanged. For each input variant, adaptation fits only a feature
standardizer and lightweight classifier.

\subsection{Instance Extraction and Frozen Representation}
\label{sec:inference}

Given an image, SAM\,3~\cite{carion2025sam3} uses a species-level noun phrase
(\eg ``zebra'' or ``whale shark'') to return a set of instance masks $M_i$,
bounding boxes $b_i$, and confidence scores. We retain detections above a
dataset-specific confidence threshold
$\tau_{\mathrm{conf}}\in\{0.3,0.5,0.8\}$. For each retained detection, we form
a square crop centred on $b_i$, with side length equal to the larger box
dimension. Crops truncated at an image boundary are padded, resized with
preserved aspect ratio to $512\times512$, and ImageNet-normalised.

We construct two representations from each detection. The \emph{unmasked}
variant retains the full crop; the \emph{masked} variant sets pixels outside
$M_i$ to black before normalisation. A frozen DINOv3
ViT-L/16~\cite{simeoni2025dinov3} maps either crop to a 1{,}024-dimensional
normalised CLS token $z_i$. The embeddings retain the same detection identifier,
all DINOv3 parameters remain fixed, and a lightweight classifier predicts
$\hat{y}_i=h_\phi(z_i)$.

\subsection{Training-Time Label Association and Adaptation}
\label{sec:training}

Classifier training requires associating each SAM\,3 detection with one
labelled animal annotation. Because a photograph may contain overlapping
animals, we use one-to-one Hungarian assignment~\cite{kuhn1955hungarian}. For
detection $i$ and ground-truth box $B_j$, the overlap fraction is
\begin{equation}
  o_{ij} = \frac{|M_i \cap B_j|}{|M_i|},
  \label{eq:mask_overlap}
\end{equation}
where pixels inside $B_j$ define its spatial support. The assignment maximises
foreground-mask overlap across all detection--annotation pairs in the image;
we reject an assigned pair when $o_{ij}<\tau_{\mathrm{overlap}}=0.2$. The
matched annotation supplies the attribute label. This association is used only
to prepare labelled embeddings: inference on new imagery requires neither
ground-truth boxes nor Hungarian matching.

For masked and unmasked inputs separately, each feature is standardised using
the training-embedding mean and standard deviation; the same statistics are
then applied to the corresponding validation, test, and deployment embeddings.
A lightweight classifier is selected and fitted on CPU for each input variant;
Sec.~\ref{sec:ablation_design} specifies the
evaluated classifier families, data splits, and evaluation protocol. Thus only
feature standardisation and classifier fitting are task- or
deployment-specific; the segmentation and visual backbone remain unchanged. Appendix
Sec.~\ref{sec:supp_sam_coverage} reports the one-time
extraction cost and compute resources.

\subsection{Attribute Classification Tasks}
\label{sec:classification}

\textbf{Task 1: Viewpoint classification.}
For the census-oriented ungulate settings, detailed poses are grouped into
\textit{left}, \textit{right}, and \textit{other}: front-left and back-left
join the left pool, front-right and back-right join the right pool, and front, back,
or ambiguous annotations form the other pool. This groups annotations
into same-view matching pools while rejecting viewpoints that do not expose a
usable flank. The additional benchmark datasets retain their native task
structures, including binary, multi-class, and multilabel viewpoint targets
(Sec.~\ref{sec:experiments}).

\textbf{Task 2: Census-annotation classification.}
Within a designated same-side pool, we predict a binary label indicating
whether the annotation exposes the standardised identifying region with the
visibility, focus, and lack of occlusion required by the definition in
Sec.~\ref{sec:intro}. This decision controls whether the annotation proceeds to
downstream identity matching.

\section{Experiments}
\label{sec:experiments}

\subsection{Datasets and Task Settings}

Our within-domain benchmark comprises 13 task settings across eight species and
seven public datasets (Table~\ref{tab:datasets}). The experimental unit is one
animal annotation: a SAM\,3 detection successfully matched to a labelled animal
instance by the procedure in Sec.~\ref{sec:training}. The same matched
annotations are used for the masked and unmasked input variants and the CNN baselines.

GZCD~\cite{gzcd2026} provides ground-level Grevy's zebra imagery from Meru
County, Kenya, while the Great Zebra and Giraffe Count
(\gls{GZGC})~\cite{parham2017animal} provides plains zebra and Masai giraffe
imagery. Each supports both \gls{VP} and \gls{CA} classification. The \gls{CA}
tasks use the designated same-side pool: right-side annotations for Grevy's
zebra and left-side annotations for plains zebra and Masai giraffe. To control
severe dominant-view imbalance, we fix the task subsets before
cross-validation: Grevy's right-viewpoint pool is capped at 1{,}000 annotations
with a 60/40 \gls{CA}+/\gls{CA}$-$ ratio, and the plains-zebra and Masai-giraffe
left-viewpoint pools are capped at 500 and 150. The plains-zebra and
Masai-giraffe \gls{CA} subsets contain 600 and 500 annotations, respectively.
These fixed subsets are shared by every method and input variant. The
expert-assigned \gls{CA} labels follow the species- and viewpoint-specific
census definitions in Sec.~\ref{sec:intro}.

Following the WildlifeDatasets toolkit~\cite{cermak2024wildlifedatasets}, we use
the native orientation labels of the five non-ungulate datasets in
Table~\ref{tab:datasets} (NyalaData, HyenaID2022, LeopardID2022, WhaleSharkID,
and SeaTurtleID2022~\cite{adam2024seaturtleid2022}) and collect no new labels.
For whale shark, we evaluate both the native
\gls{L}/\gls{R}/\gls{B} task and an \gls{L}/\gls{R} task that excludes the rare
Back class. Sea-turtle orientation is not purely mutually exclusive, so we use
two complementary protocols. The first is six-class classification with
identity--date encounter groups. The second excludes ``other'', learns three
binary outputs (is-left, is-right, and is-top), and decodes them into five
orientations: left, right, top, top-left, and top-right.

\begin{table}[t]
\centering
\caption{Within-domain task subsets after SAM\,3 detection and annotation
matching. Counts in parentheses follow the displayed label order. $T$, $TL$,
and $TR$ denote top, top-left, and top-right. Sea-turtle multilabel predictions
are scored after decoding
to the five displayed orientations.}
\label{tab:datasets}
\setlength{\tabcolsep}{2.5pt}
\renewcommand{\arraystretch}{0.88}
\scriptsize
\begin{tabular}{@{}llp{6.2cm}r@{}}
\toprule
Species & Dataset & Task and label counts & $N$ \\
\midrule
\multicolumn{4}{@{}l}{\textit{Census-annotation classification}} \\
Grevy's zebra & GZCD & \gls{CA}+/\gls{CA}$-$ (4{,}014/2{,}677) & 6{,}691 \\
Plains zebra & \gls{GZGC} & \gls{CA}+/\gls{CA}$-$ (413/187) & 600 \\
Masai giraffe & \gls{GZGC} & \gls{CA}+/\gls{CA}$-$ (297/203) & 500 \\
\midrule
\multicolumn{4}{@{}l}{\textit{Viewpoint classification}} \\
Grevy's zebra & GZCD & \gls{L}/\gls{R}/\gls{O} (735/1{,}000/493) & 2{,}228 \\
Plains zebra & \gls{GZGC} & \gls{L}/\gls{R}/\gls{O} (500/278/104) & 882 \\
Masai giraffe & \gls{GZGC} & \gls{L}/\gls{R}/\gls{O} (150/83/20) & 253 \\
Nyala & NyalaData & \gls{L}/\gls{R} (973/969) & 1{,}942 \\
Hyena & HyenaID2022 & \gls{L}/\gls{R}/\gls{O} (1{,}428/1{,}440/109) & 2{,}977 \\
Leopard & LeopardID2022 & \gls{L}/\gls{R}/\gls{O} (2{,}153/2{,}375/30) & 4{,}558 \\
Whale shark & WhaleSharkID & \gls{L}/\gls{R}/\gls{B} (4{,}271/3{,}070/307) & 7{,}648 \\
Whale shark & WhaleSharkID & \gls{L}/\gls{R} (4{,}271/3{,}070) & 7{,}341 \\
Sea turtle & SeaTurtleID2022 & Group 6-class ($L/R/T/TL/TR/O$) & 4{,}907 \\
Sea turtle & SeaTurtleID2022 & 3-output multilabel ($L/R/T/TL/TR$) & 4{,}767 \\
\bottomrule
\end{tabular}
\end{table}

These totals include only annotations successfully associated with a SAM\,3
detection. Association coverage is 95.1--100\% except for GZCD (56.9\%);
complete counts are in Appendix
Table~\ref{tab:sam_coverage}. Because most datasets provide boxes, this measures
detection-to-annotation association rather than mask-boundary accuracy.

\subsection{Within-Domain Protocol and Metrics}
\label{sec:ablation_design}


We use five outer folds with seed 42. Training, validation, and test annotation
identifiers are disjoint in every fold, and each annotation appears once as
outer test data. All tasks except the sea-turtle group protocol use
annotation-level stratification by viewpoint class, or by the joint
viewpoint--\gls{CA} label for \gls{CA}. Sea-turtle groups combine identity and
capture date, keeping each same-day encounter in one fold while allowing an
individual to recur on different dates. The disjoint 15\% inner validation set
follows the same grouping. This matched protocol provides controlled estimates
of within-dataset generalisation and data efficiency;
Sec.~\ref{sec:cross_domain_exp} evaluates transfer to different events,
locations, datasets, and species.

To measure data efficiency, we subsample the training pool at 12 percentages:
1, 5, 10, 20, 30, 40, 50, 60, 70, 80, 90, and 100\%. Sampling preserves the
task's class or joint-stratum composition where possible. Each fold, fraction, and
annotation identifier is reused across masked and unmasked inputs and across
our approach and CNN training, leaving model family and input masking as the only
changed factors. Test folds remain fixed and are never used for early stopping.

For our approach, we compare six lightweight classifier families:
XGBoost~\cite{chen2016xgboost}, Random Forest~\cite{breiman2001random},
Logistic Regression, SVM, Naive Bayes, and a two-layer MLP
(512$\rightarrow$256, ReLU, Adam). A feature-wise z-score
standardisation is fitted on each training subset and applied unchanged to its
validation and test embeddings. Classifier families are selected using
inner-validation scores only. A learning curve that reports a particular
classifier family holds it fixed across all fractions
rather than taking a different test-set winner at each budget, so no test-set
information influences the choice of classifier family or training fraction.

Our primary metric is macro F1, the unweighted mean of the per-class F1 scores,
where each class F1 is the harmonic mean of that class's precision and recall.
Because several settings are strongly imbalanced, this equal weighting of
classes prevents a dominant viewpoint or the majority \gls{CA} label from hiding
poor performance on the rare class; accuracy is reported as a secondary metric. For the sea-turtle multilabel protocol, the
primary score is macro F1 over the five decoded orientation labels. We report
means and fold variability over the five held-out test folds. For a single
method and input variant, $N_{\mathrm{conv}}$ is the smallest tested training
budget whose mean macro F1 is at least $F1_{100}-0.03$, where $F1_{100}$ is mean
macro F1 at the 100\% training budget; we do not interpolate between budgets.
Thus $N_{\mathrm{conv}}$ measures how quickly each curve approaches its own
$F1_{100}$ and does not compare methods with different $F1_{100}$ values. The shared-target budget
$N_T$ defined next provides the cross-method comparison at a common performance
level.


\subsection{CNN Baselines and Shared-Target Comparison}

Following ~\cite{upadhyay2025mavric}, we
fine-tune ImageNet-pretrained EfficientNet-B4~\cite{tan2019efficientnet} for all
\gls{VP} settings and ImageNet-pretrained ResNet-50~\cite{he2016resnet} for
the three \gls{CA} settings. Each CNN receives the same SAM-matched square crop,
fold assignment, validation set, and fraction-specific training annotations as
our approach. EfficientNet-B4 and ResNet-50 use $380\times380$ and $224\times224$
inputs, respectively. The conventional baseline retains the crop background.
For the controlled terrestrial masking comparison, we additionally fine-tune
CNNs after setting pixels outside the SAM mask to the ImageNet mean, which is
zero after normalisation.

CNNs are optimised end-to-end with AdamW (learning rate $10^{-4}$, weight decay
$10^{-4}$), class-weighted cross-entropy, and batch size 16 for at most 20
epochs. The multilabel sea-turtle model instead uses three-output weighted binary
cross-entropy. We select the epoch with highest validation macro F1 and stop
after five non-improving epochs. Training uses mild colour jitter and no
horizontal flips; this avoids changing directional \gls{VP} labels. Runs are
deterministic with seed 42.

We use the same CNN training protocol for every setting rather than performing
a separate hyperparameter search for each task. This comparison therefore reflects the
cost of adapting a conventional fine-tuned CNN to a new species or deployment
without additional tuning, which is the setting our approach targets, rather
than a maximally tuned CNN upper bound. The controlled masked-input comparison
(Sec.~\ref{sec:results}) holds the crops, folds, and fractions fixed so that
only the model family differs, isolating the effect of replacing end-to-end
fine-tuning with a frozen backbone and a lightweight classifier.

Because our approach and the CNNs can have different full-training F1 scores,
their label requirements are compared at a shared performance target
\begin{equation}
T=\min\!\left(F1_{\mathrm{Ours},100},F1_{\mathrm{CNN},100}\right)-0.03.
\label{eq:shared_target}
\end{equation}
For each method, $N_T$ is the first tested budget at which the mean curve reaches
$T$ and remains at or above $T$ at every larger tested budget. This sustained
crossing avoids assigning label efficiency to an isolated fluctuation. Counts
are the mean numbers of training annotations actually used across folds; we do
not interpolate between tested budgets.

\subsection{Cross-Domain Transfer}
\label{sec:cross_domain_exp}

We evaluate three zero-shot transfer settings. For \textbf{cross-event and cross-county
\gls{CA} transfer}, the source is GZCD ground-level imagery from the 2016 and
2018 census events in Meru County. The target, GGR2024~\cite{ggr2024}, is a new
census event covering Meru and four unseen counties: Laikipia, Isiolo, Marsabit,
and Samburu. We also report five-fold training on GGR2024 as a target-trained
reference. For \textbf{cross-dataset, same-species \gls{VP} transfer}, we train
on \gls{GZGC} plains zebra and test on StripeSpotter plains zebra from Ol Pejeta
Conservancy~\cite{cermak2024wildlifedatasets}. For \textbf{cross-dataset,
cross-species \gls{VP} transfer}, we train on GZCD Grevy's zebra and test on the
same StripeSpotter plains-zebra annotations. StripeSpotter contains only left
and right viewpoints; we therefore report the mean of left- and right-class F1,
together with three-class accuracy so that a source model's ``other''
predictions are counted as errors.

Masked and unmasked transfer use the same target annotations. For each input
variant, we select the classifier family with the highest mean source-domain
outer-fold F1 at the 100\% training budget. Each source fold fits a feature standardizer
and classifier, which are applied unchanged to target embeddings with matching
preprocessing; probabilities are averaged across the five models. Target labels
are used only to compute metrics, never for selection, standardisation, or
refitting. Uncertainty in the masked--unmasked F1 difference uses
20{,}000 paired target-cluster bootstrap replicates (seed 42): GGR2024 images
are resampled within county and StripeSpotter identities are resampled. These
intervals condition on the fitted source ensembles. The selected classifier
families and further details are in Appendix Sec.~\ref{sec:supp_cross_domain}.

\section{Results}
\label{sec:results}

\subsection{Within-Domain Performance}

\begin{figure}[!tb]
\centering
\newenvironment{qualcell}[1]{%
  \begin{minipage}[t]{#1}
  \centering
}{\end{minipage}}
\begin{qualcell}{0.205\textwidth}
  \includegraphics[width=.9\linewidth]{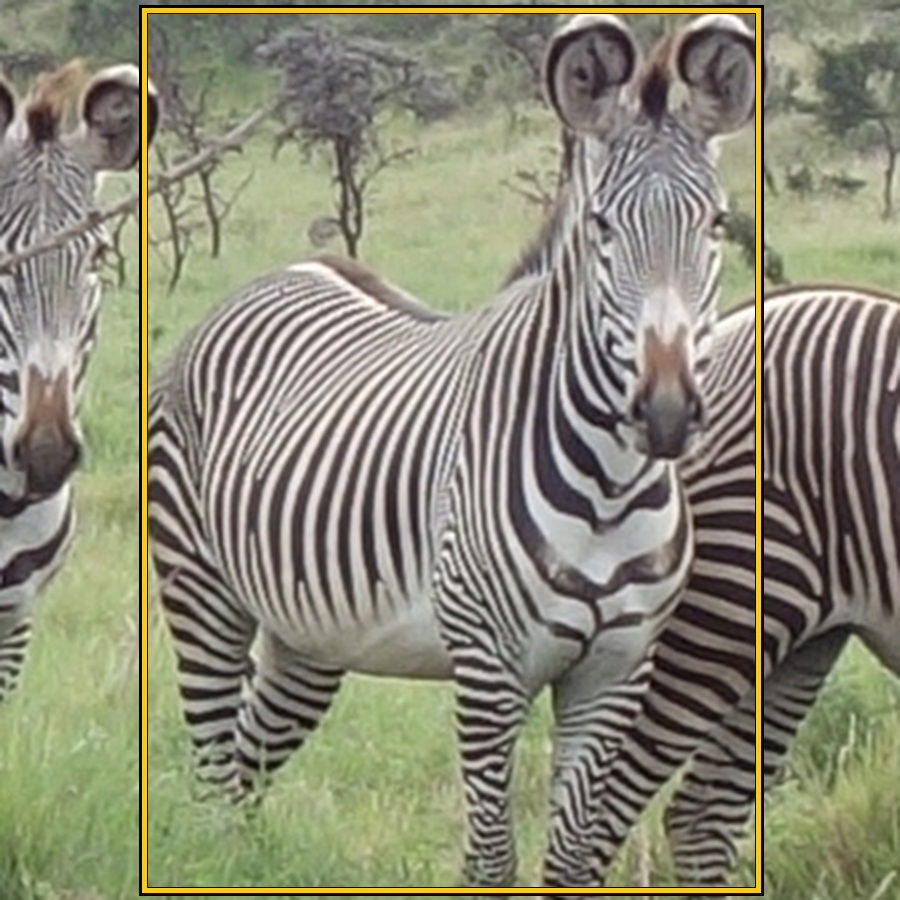}\\[-1pt]
  {\scriptsize \textbf{(a) VP, U}\\GT: right; pred: left}
\end{qualcell}\hfill
\begin{qualcell}{0.205\textwidth}
  \includegraphics[width=.9\linewidth]{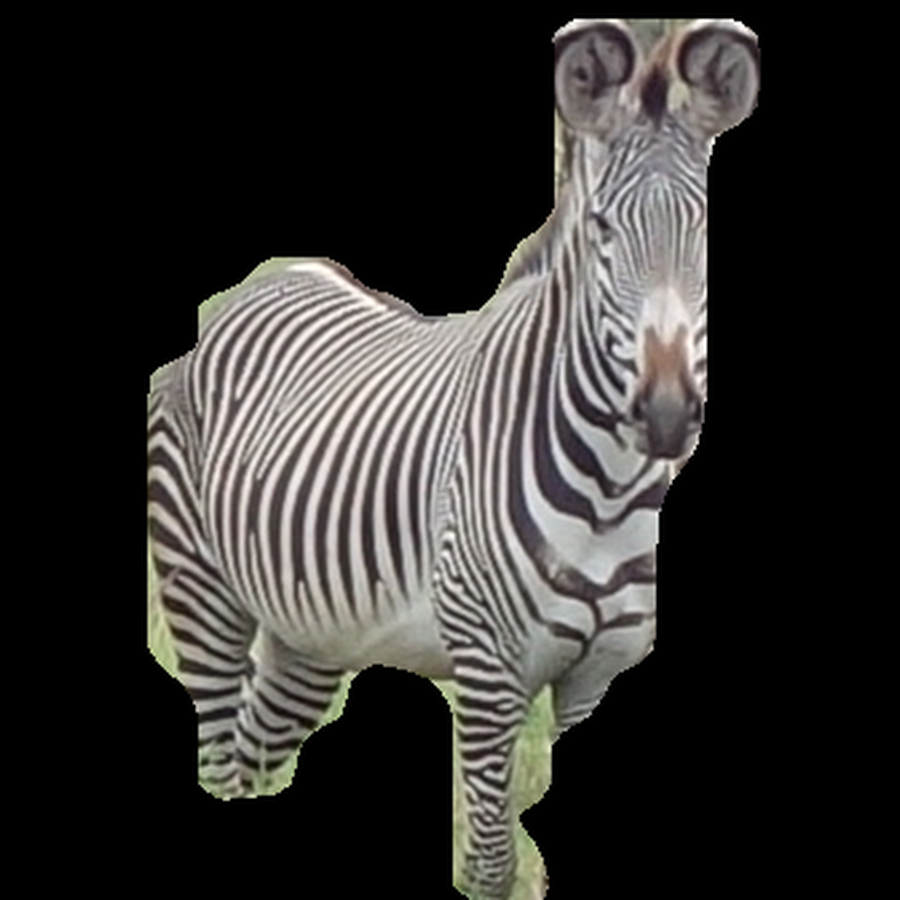}\\[-1pt]
  {\scriptsize \textbf{(b) VP, M}\\GT: right; pred: right}
\end{qualcell}\hfill
\begin{qualcell}{0.205\textwidth}
  \includegraphics[width=.9\linewidth]{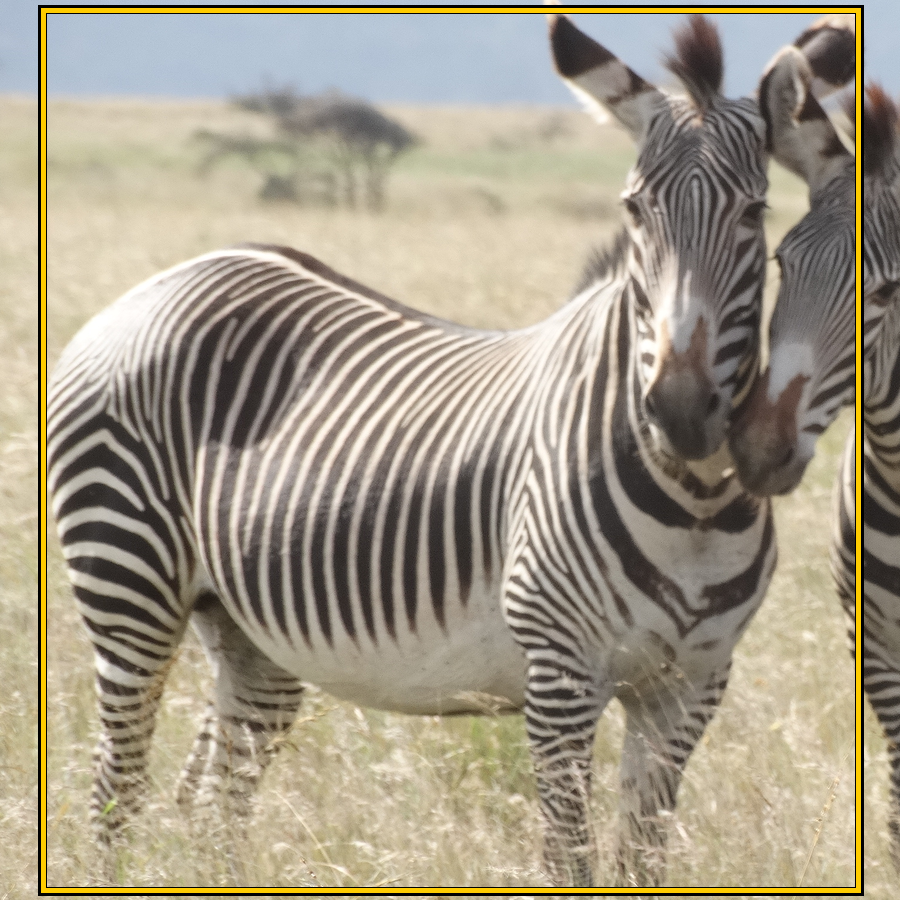}\\[-1pt]
  {\scriptsize \textbf{(c) CA, U}\\GT: CA$+$; pred: CA$-$}
\end{qualcell}\hfill
\begin{qualcell}{0.205\textwidth}
  \includegraphics[width=.9\linewidth]{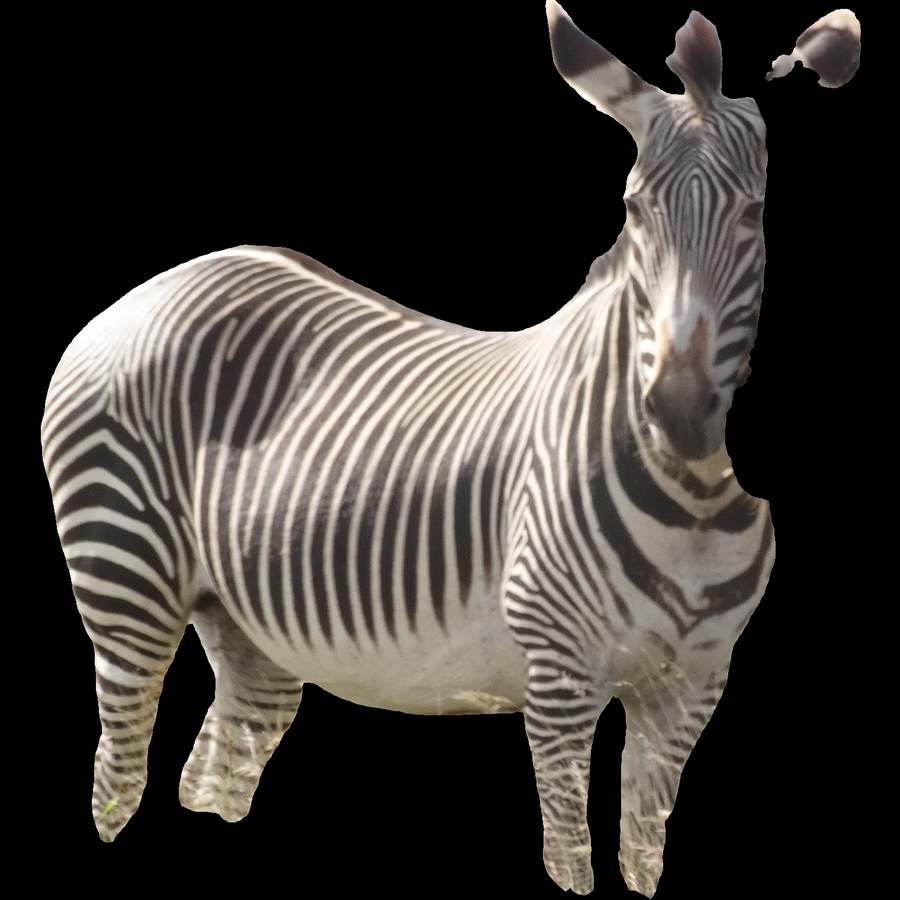}\\[-1pt]
  {\scriptsize \textbf{(d) CA, M}\\GT: CA$+$; pred: CA$+$}
\end{qualcell}

\vspace{2pt}
\begin{qualcell}{0.16\textwidth}
  \includegraphics[width=.9\linewidth]{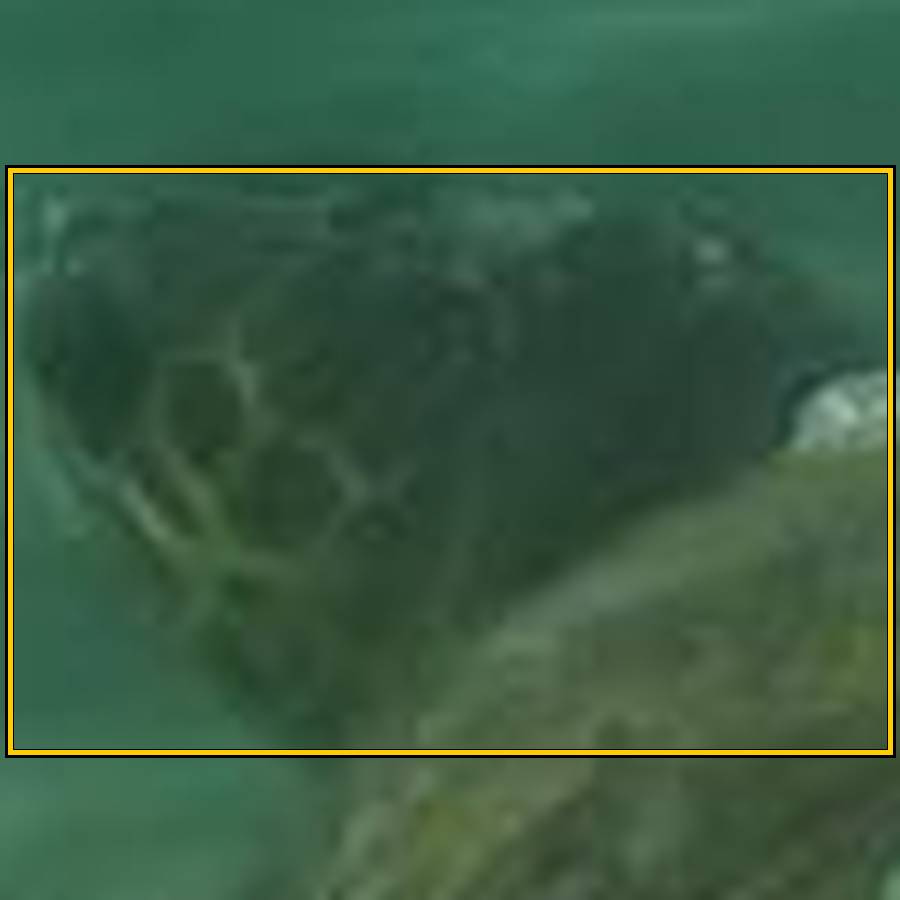}\\[-1pt]
  {\scriptsize \textbf{(e) Aquatic, U}\\GT: top-left; pred: top-left}
\end{qualcell}\hfill
\begin{qualcell}{0.16\textwidth}
  \includegraphics[width=.9\linewidth]{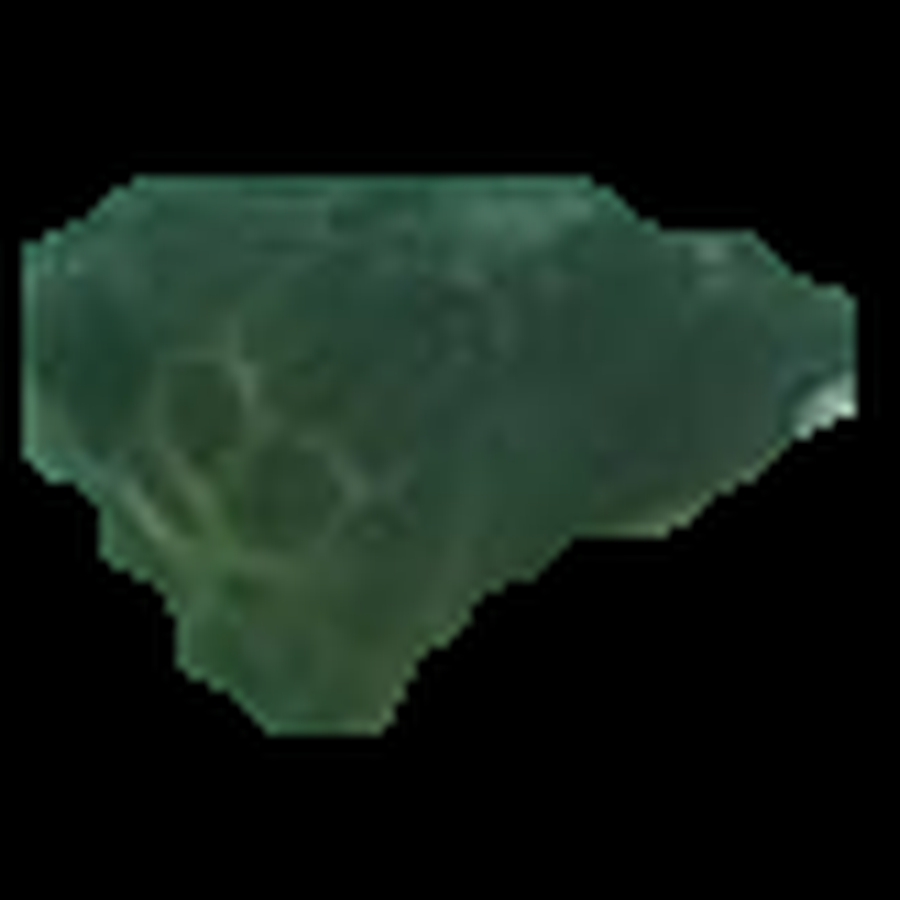}\\[-1pt]
  {\scriptsize \textbf{(f) Aquatic, M}\\GT: top-left; pred: top-right}
\end{qualcell}\hfill
\begin{qualcell}{0.16\textwidth}
  \includegraphics[width=.9\linewidth]{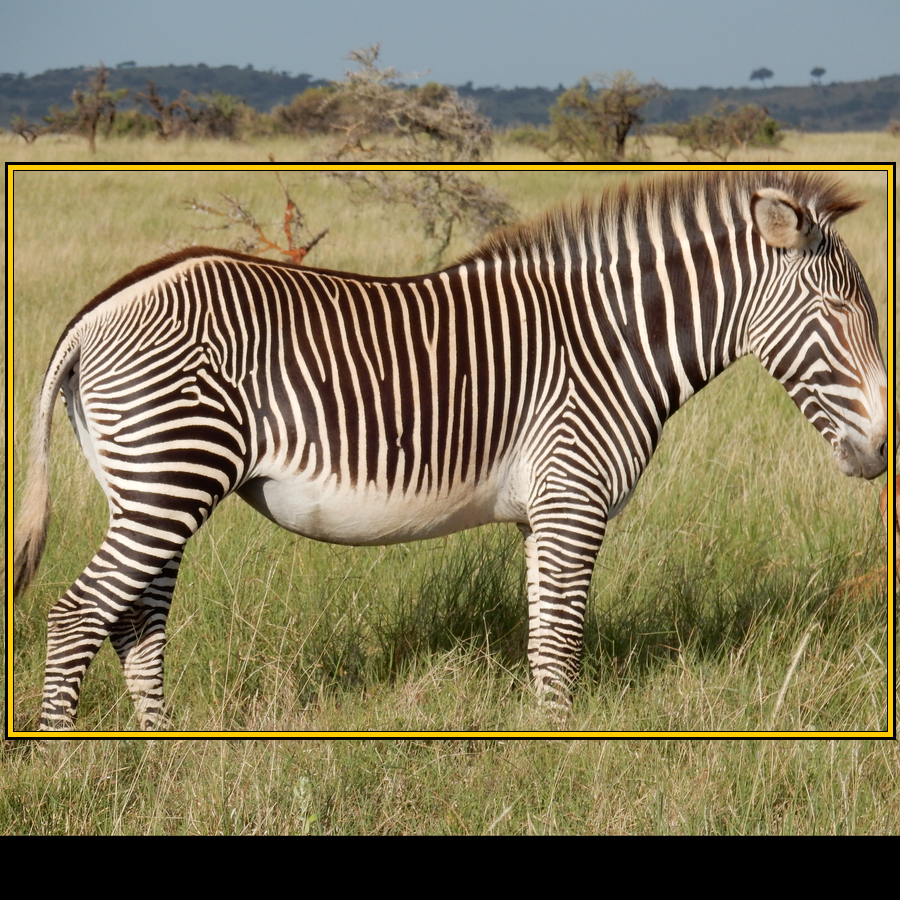}\\[-1pt]
  {\scriptsize \textbf{(g) GZCD source, U}\\CA$+$ annotation}
\end{qualcell}\hfill
\begin{qualcell}{0.16\textwidth}
  \includegraphics[width=.9\linewidth]{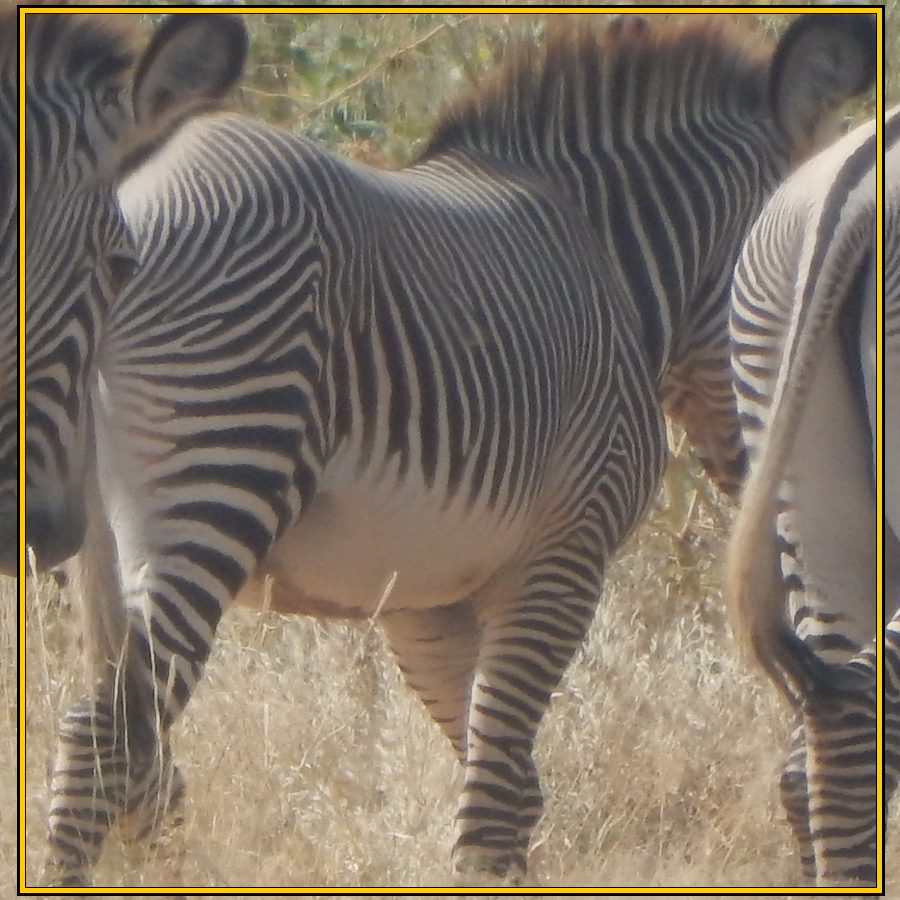}\\[-1pt]
  {\scriptsize \textbf{(h) GGR2024 target, U}\\CA$+$ annotation}
\end{qualcell}\hfill
\begin{qualcell}{0.16\textwidth}
  \includegraphics[width=.9\linewidth]{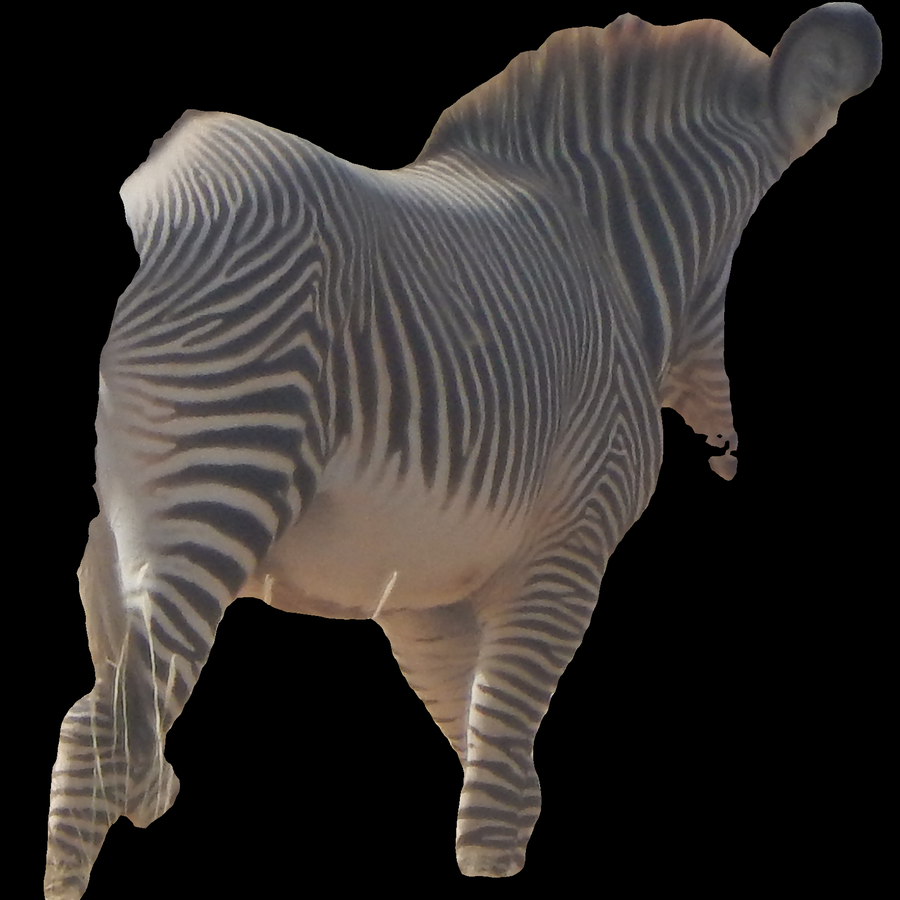}\\[-1pt]
  {\scriptsize \textbf{(i) GGR2024 target, M}\\same annotation}
\end{qualcell}
\caption{Qualitative masking examples. Panels (a)--(f) include held-out SVM
predictions; panels (g)--(i) illustrate the GZCD/GGR2024 domain change and
paired target inputs, not a prediction comparison. U is unmasked and M is
background-masked; yellow outlines are for visualisation only. In these cases,
the masked model predicts the terrestrial labels correctly, while the unmasked
model predicts the aquatic label correctly. GT = ground truth.}
\label{fig:qualitative_masking}
\end{figure}

\textbf{Effect of background masking.}
The full-data macro-F1 scores in Table~\ref{tab:within_domain} show that the effect of
masking depends on the task setting. For the six Grevy's zebra,
plains zebra, and Masai giraffe \gls{VP} and \gls{CA} settings, masking raises
macro F1 by 0.013--0.067. For the other three terrestrial species, the masked
and unmasked scores differ by at most 0.007; hyena is the only terrestrial
setting in which the unmasked score is higher, also by 0.007. In contrast,
unmasked embeddings improve all four aquatic settings by 0.003--0.032 macro
F1. We therefore use masked inputs for the terrestrial convergence results
and unmasked inputs for the aquatic convergence results, while reporting both
input variants in the table. Complete full-data metrics, including accuracy, are
reported in \mbox{Appendix Table~\ref{tab:within_domain_full}}.
Figure~\ref{fig:qualitative_masking} illustrates representative terrestrial,
aquatic, and cross-domain cases.

\begin{table}[t]
\centering
\caption{Within-domain macro-F1 and data-efficiency results across 13 task
settings and eight species. Full-data F1 is mean $\pm$ sample standard
deviation over five folds. Classifier (M/U) lists the family selected for masked
and unmasked inputs; $N_{100}$ is the mean full training-pool size. Input
identifies the variant used for $N_{\mathrm{conv}}$, whose F1 is within 0.03 of that curve's
full-data F1. $N_{\mathrm{conv}}$ is reported as annotation count (training
fraction); counts are rounded to the nearest annotation. M = masked,
U = unmasked, WS = whale shark.}
\label{tab:within_domain}
\setlength{\tabcolsep}{1.6pt}
\renewcommand{\arraystretch}{0.82}
\scriptsize
\begin{tabular}{@{}llcrcccrr@{}}
\toprule
 & & & & \multicolumn{1}{c}{Masked} & \multicolumn{1}{c}{Unmasked} & & & \\
\cmidrule(lr){5-5}\cmidrule(lr){6-6}
Species & Task & Clf. M/U & $N_{100}$ & F1 & F1 & Input & $N_{\mathrm{conv}}$ & F1$_{\mathrm{conv}}$ \\
\midrule
\multicolumn{9}{@{}l}{\textit{Census-annotation classification}} \\
Grevy's zebra & \gls{CA} & SVM/SVM & 4{,}550 & \mstdinline{0.946}{0.011} & \mstdinline{0.932}{0.004} & M & 228 (5\%) & .925 \\
Plains zebra  & \gls{CA} & LR/LR   &   408   & \mstdinline{0.852}{0.030} & \mstdinline{0.785}{0.039} & M & 286 (70\%) & .833 \\
Masai giraffe & \gls{CA} & SVM/LR  &   340   & \mstdinline{0.923}{0.024} & \mstdinline{0.877}{0.033} & M & 170 (50\%) & .908 \\
\midrule
\multicolumn{9}{@{}l}{\textit{Viewpoint classification: terrestrial}} \\
Grevy's zebra & \gls{VP} & SVM/SVM & 1{,}514 & \mstdinline{0.860}{0.007} & \mstdinline{0.825}{0.011} & M & 453 (30\%) & .831 \\
Plains zebra  & \gls{VP} & SVM/LR  &   600   & \mstdinline{0.946}{0.019} & \mstdinline{0.930}{0.019} & M & 239 (40\%) & .931 \\
Masai giraffe & \gls{VP} & LR/LR   &   172   & \mstdinline{0.985}{0.025} & \mstdinline{0.958}{0.036} & M & 136 (80\%)$^{*}$ & .963 \\
Nyala         & \gls{VP} & MLP/MLP & 1{,}320 & \mstdinline{0.997}{0.003} & \mstdinline{0.993}{0.005} & M &  66 (5\%) & .971 \\
Hyena         & \gls{VP} & MLP/MLP & 2{,}024 & \mstdinline{0.865}{0.032} & \mstdinline{0.871}{0.030} & M & 808 (40\%) & .842 \\
Leopard       & \gls{VP} & MLP/MLP & 3{,}099 & \mstdinline{0.811}{0.030} & \mstdinline{0.808}{0.047} & M & 1{,}240 (40\%) & .802 \\
\midrule
\multicolumn{9}{@{}l}{\textit{Viewpoint classification: aquatic}} \\
WS (L/R/B)    & \gls{VP} & MLP/MLP & 5{,}200 & \mstdinline{0.842}{0.013} & \mstdinline{0.852}{0.017} & U & 1{,}560 (30\%) & .830 \\
WS (L/R)      & \gls{VP} & MLP/MLP & 4{,}991 & \mstdinline{0.966}{0.004} & \mstdinline{0.968}{0.006} & U & 250 (5\%) & .941 \\
Sea turtle (group) & \gls{VP} & SVM/SVM & 3{,}388 & \mstdinline{0.787}{0.029} & \mstdinline{0.816}{0.012} & U & 1{,}355 (40\%) & .796 \\
Sea turtle (multi) & \gls{VP} & MLP/MLP & 3{,}241 & \mstdinline{0.806}{0.015} & \mstdinline{0.838}{0.012} & U & 972 (30\%) & .814 \\
\bottomrule
\end{tabular}

{\scriptsize $^{*}$The Masai giraffe \gls{VP} estimate has high fold
variability; the complete dataset contains 253 annotations.}
\end{table}

\textbf{Data efficiency.}
Across the selected input variants, $N_{\mathrm{conv}}$ ranges from 66 to
1{,}560 annotations (Table~\ref{tab:within_domain}). Six of the nine
terrestrial settings require at most 286 annotations. For example, Grevy's
zebra \gls{CA} reaches 0.925 macro F1 with 228 annotations, compared with
0.946 at the full training size. Nyala \gls{VP} reaches 0.971 with 66
annotations, compared with 0.997 at full size. The larger requirements occur
for Grevy's zebra \gls{VP} (453), hyena \gls{VP} (808), and leopard \gls{VP}
(1{,}240). Within the Grevy's zebra \gls{VP} task, the model trained at 5\%
($n\approx74$) already classifies held-out \gls{CA}-positive right-viewpoint
annotations with 0.990 accuracy; its overall \gls{VP} curve reaches
$N_{\mathrm{conv}}=453$ at 0.831 macro F1.

Leopard has only 30 ``other'' annotations versus 2{,}153 left and 2{,}375 right.
This imbalance is consistent with its 0.989 accuracy but lower 0.811 macro F1;
its selected convergence budget is 40\%. Fold-wise variability is reported in
Appendix Table~\ref{tab:nconv_foldwise}.

\subsection{Comparison with Fine-Tuned CNNs}

\begin{figure}[!tb]
\centering
\includegraphics[width=0.94\textwidth]{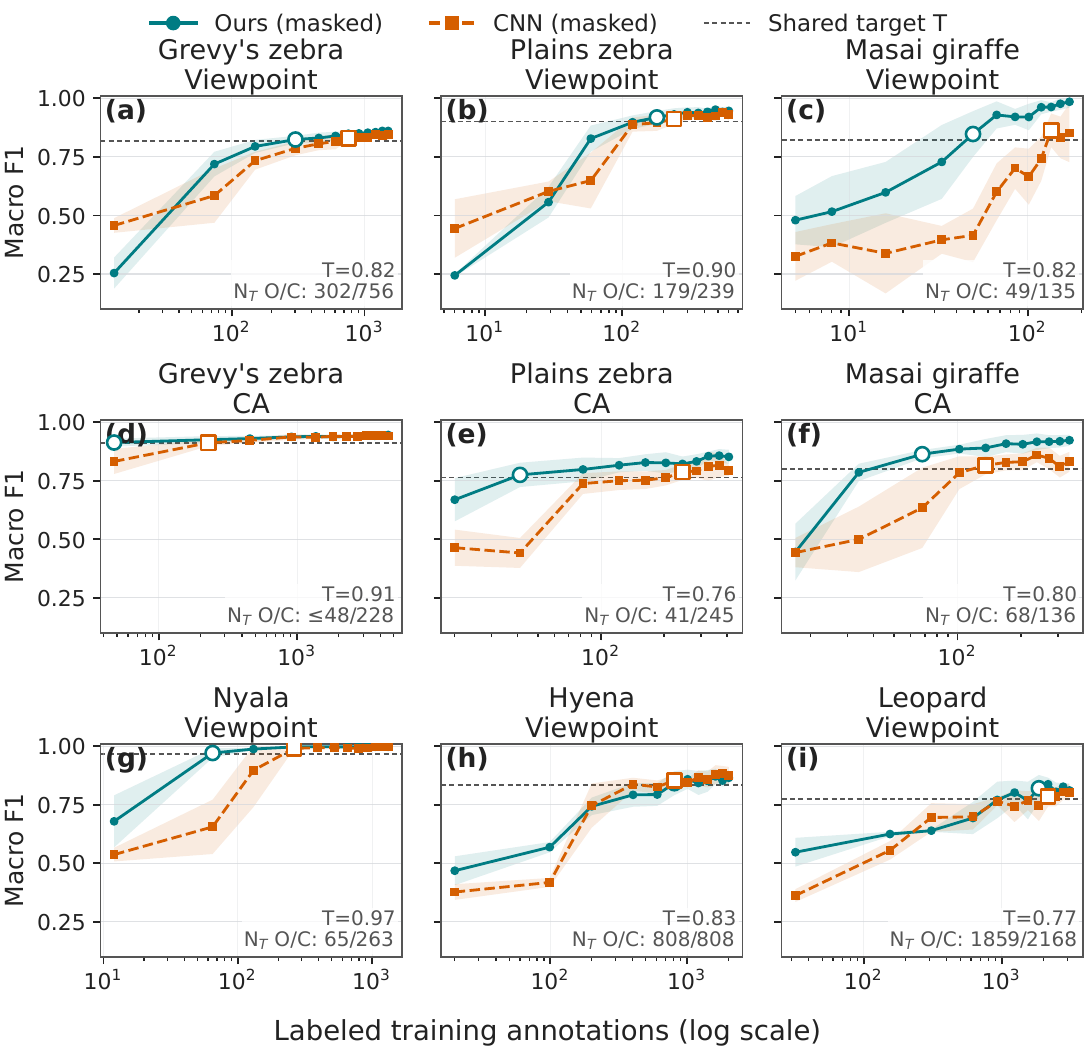}
\caption{Terrestrial learning curves under matched masked inputs. \gls{VP}
panels compare Ours with ImageNet-pretrained EfficientNet-B4; \gls{CA} panels
compare Ours with ImageNet-pretrained ResNet-50. Curves show mean macro F1
$\pm$ one standard deviation over five matched folds. The dashed line is the
shared target $T$ from Eq.~\ref{eq:shared_target}. Hollow markers indicate
the smallest tested training budget at which mean F1 reaches $T$ and remains
at or above it for all larger budgets; $N_T$ gives the corresponding Ours/CNN
annotation counts. For
Grevy's zebra \gls{CA}, $N_T\leq48$ indicates that Ours reaches the target
at the lowest tested budget.}
\label{fig:terrestrial_masked_cnn}
\end{figure}

\textbf{Controlled masked-input comparison.}
Figure~\ref{fig:terrestrial_masked_cnn} holds both the matched annotations and
masked inputs fixed. The frozen-DINOv3 classifiers have higher full-data macro
F1 in eight of the nine terrestrial settings. Hyena is the exception, with
EfficientNet-B4 higher by 0.008. The frozen-DINOv3 classifiers reach the shared target with fewer annotations
in eight settings and tie the CNN for hyena. For Grevy's zebra \gls{CA}, our
approach reaches 0.946 full-data F1 versus 0.941 for ResNet-50 and meets the
shared target at the lowest tested budget ($n{\approx}48$), compared with 228
annotations for ResNet-50. Where our approach requires fewer annotations, the
reduction ranges from 1.2$\times$ to 6.0$\times$. The large difference for
Masai giraffe \gls{VP} should be read together with its fold variability
because this is the smallest dataset. Fold-wise shared-target fractions in
Appendix Table~\ref{tab:nt_foldwise} show that exact crossing budgets vary,
especially for small or imbalanced settings.

\textbf{Terrestrial system comparison.}
The masked DINOv3 approach matches or exceeds the unmasked CNN
full-data macro F1 in all six Grevy's zebra, plains zebra, and Masai giraffe
settings, with differences from 0.000 to 0.095. It also reaches the shared
target with 2.0$\times$ to 5.0$\times$ fewer annotations in every setting.
This is a system-level comparison with conventional CNN fine-tuning; because
both the model family and input preprocessing differ, it is not a
representation-only ablation. A compact
six-task summary is provided in
\mbox{Appendix Fig.~\ref{fig:terrestrial_deployment_supp}}.

\textbf{Aquatic comparison.}
For aquatic species, Appendix Fig.~\ref{fig:aquatic_cnn} compares our
frozen-feature approach with EfficientNet-B4, both using unmasked inputs. The CNN has the higher full-data
macro F1 in all four settings, but the differences are 0.005--0.023 and
therefore remain within 0.03. Our approach reaches the shared target with
fewer annotations for whale shark L/R and sea turtle multilabel
classification, ties the CNN for sea turtle group classification, and
requires more annotations for the three-class whale shark task. The masking
comparison further localizes the whale shark difference: the rare Back class
has F1 0.618 when masked and 0.644 when unmasked, whereas the left- and
right-class F1 scores each change by at most 0.002. For the two sea-turtle
protocols, retaining background raises full-data macro F1 by 0.029 and 0.032.
Thus unmasked input is better in all four aquatic settings,
but the magnitude differs: the whale-shark change is small and concentrated in
the rare Back class, whereas the SeaTurtleID2022 crops centred on annotated head
boxes show larger differences. Masking pixels outside the detected head may
remove body or scene cues that help determine orientation
(Fig.~\ref{fig:qualitative_masking}(e,f)). This interpretation is not causal:
we did not vary mask extent independently of species or dataset. We therefore
treat masking as a validation-selected input choice, not a property of aquatic
taxa.

\begin{table}[H]
\centering
\caption{Matched cross-domain transfer. M$\rightarrow$M and U$\rightarrow$U
mean that source and target use matching masked or unmasked preprocessing;
target labels are used only for evaluation. \gls{CA} reports macro F1.
StripeSpotter F1 averages left and right; accuracy also penalises ``other''
predictions. Zero-shot rows are five-model ensembles; the target-trained row is
five-fold mean $\pm$ standard deviation.}
\label{tab:cross_domain}
\setlength{\tabcolsep}{2pt}
\renewcommand{\arraystretch}{0.86}
\scriptsize
\begin{tabular}{@{}lccccc@{}}
\toprule
 & & \multicolumn{2}{c}{M$\rightarrow$M} & \multicolumn{2}{c}{U$\rightarrow$U} \\
\cmidrule(lr){3-4}\cmidrule(lr){5-6}
Setting & $n$ & Acc & F1 & Acc & F1 \\
\midrule
\multicolumn{6}{@{}l}{\textit{CA, cross-event/county (GZCD$\rightarrow$GGR2024)}} \\
Zero-shot                 & 795 & .869 & .864 & .842 & .835 \\
Target-trained (5-fold CV)& 795 & $.912\pm.026$ & $.911\pm.027$ & $.878\pm.025$ & $.876\pm.025$ \\
\midrule
\multicolumn{6}{@{}l}{\textit{VP, cross-dataset to StripeSpotter (zero-shot)}} \\
\gls{GZGC}$\rightarrow$StripeSpotter (same species) & 824 & .988 & .990 & .979 & .984 \\
GZCD$\rightarrow$StripeSpotter (cross species) & 824 & .965 & .973 & .647 & .716 \\
\bottomrule
\end{tabular}
\end{table}

\subsection{Cross-Domain Transfer Performance}
\label{sec:cross_domain}

\textbf{Cross-event and cross-county \gls{CA} transfer.}
On GGR2024, the GZCD-trained masked pipeline reaches 0.869 accuracy and
0.864 macro F1, while the independently selected and fitted unmasked pipeline
reaches 0.842 accuracy and 0.835 macro F1
(Table~\ref{tab:cross_domain}). The target comprises 112 Meru annotations from
the new event and 683 (85.9\%) from four counties absent from source training,
so most target annotations come from counties absent from source training. Figure
\ref{fig:qualitative_masking}(g--i) illustrates the source--target appearance
change. Relative to the corresponding target-trained references, the zero-shot
gaps are 0.047 F1 for the masked pipeline and 0.041 for the unmasked pipeline.
Thus both pipelines transfer across census event and geography, with the
masked pipeline 0.029 F1 higher (paired 95\% cluster-bootstrap CI:
$[0.007,0.052]$).

\textbf{Cross-dataset and cross-species transfer.}
For StripeSpotter, SAM\,3 produces 1{,}210 detections and Hungarian matching
retains 824 pairs, covering all 824 labelled animal annotations. Same-species
transfer from \gls{GZGC} plains zebra exceeds 0.98 F1 for both input variants:
0.988 accuracy and 0.990 binary F1 masked, and 0.979 accuracy and 0.984 F1
unmasked. When both dataset and species change, transfer from GZCD Grevy's
zebra to StripeSpotter plains zebra reaches 0.965 accuracy and 0.973 F1 with
the masked pipeline, compared with 0.647 accuracy and 0.716 F1 unmasked. The
masked--unmasked F1 differences, computed from unrounded scores, are 0.007 (95\% CI: $[-0.001,0.019]$) and
0.257 (95\% CI: $[0.191,0.333]$), respectively; the same-species interval
includes zero. The input variants use independently selected classifiers, and
the domains differ in more than background; these results therefore do not
isolate the effect of masking.

%
%
%
%


\section{Conclusion and Future Work}
\label{sec:conclusion}

We presented a modular approach to the upstream \gls{VP} and \gls{CA} tasks in
census-oriented wildlife \gls{re-ID}. Across 13 settings, eight species, and
seven datasets, lightweight classifiers on frozen DINOv3 embeddings reach
within 0.03 of full-data macro F1 with 66--1{,}560 labels. Under matched masked
inputs, frozen-DINOv3 classifiers have higher full-data F1 than the CNN in eight
of nine terrestrial settings and reach the shared target with fewer labels in
eight. Across six African-ungulate tasks, masked frozen-DINOv3 classifiers also
match or exceed conventional unmasked CNNs, using 20--50\% as many labels at
the shared target. On all four aquatic
tasks, the unmasked frozen-DINOv3 classifiers remain within 0.03 F1 of
EfficientNet-B4.

The results also show that whether to remove background depends on the deployment
domain. In matched zero-shot comparisons, masking improves
cross-event and cross-county \gls{CA} from 0.835 to 0.864 and cross-species
\gls{VP} from 0.716 to 0.973. Same-species transfer between zebra datasets is
similar for masked and unmasked models (0.990 versus 0.984), and the confidence
interval for their difference includes zero. All four aquatic tasks perform
better with unmasked inputs. For sea turtles, masking outside the detected head
may remove body or scene cues for orientation. Because these comparisons select
the two classifiers independently and change several visual factors between
domains, they do not isolate background as the cause. Background masking should
be selected through validation rather than applied universally.

The evaluation has several limitations. First, \gls{CA} is evaluated only in
three African-ungulate settings because comparable labels are unavailable
elsewhere. Second, all methods use matched folds with disjoint training,
validation, and test annotations, but---except for the sea-turtle group
protocol---the folds do not consistently separate source images, encounters, or
individuals; incomplete metadata prevent a uniform grouped protocol. Third, we
study one frozen backbone and use a fixed CNN training protocol rather than
tuning each task exhaustively. Fourth, transfer changes multiple ecological and
imaging factors, and one comparison selects different classifier families
between input variants. Finally, SAM\,3 association is evaluated against labelled
boxes rather than pixel-level masks, and classification errors are not propagated
to identity matching or population estimates.

Future work should separate source images and, where metadata permit, encounters
and individuals across splits; compare frozen backbones such as
DINOv2~\cite{oquab2024dinov2} and BioCLIP~\cite{stevens2024bioclip}; isolate
background effects while holding the classifier family fixed; quantify downstream
effects on identity matching and census estimates; and extend to aerial imagery
and video such as KABR raw videos~\cite{KABR_Raw_Videos}.
The released code extracts embeddings locally from the source datasets.

\section*{Ethics Statement}

The data used in this work were collected in accordance with Kenya's National
Commission for Science, Technology and Innovation research license
NACOSTI/P/22/18214 and Princeton University's Institutional Animal Care and Use
Committee protocol 1835F. We use non-invasive wildlife photographs and derived
annotations, with no additional animal handling or field disturbance
introduced by our computational experiments. Results are reported in aggregate,
and the work is intended to support conservation monitoring and responsible
population censusing.

\section*{Acknowledgments}

This work is supported by the Imageomics Institute, the ICICLE Institute, and
the Finnish Cultural Foundation. The Imageomics Institute is funded by the
U.S. National Science Foundation's Harnessing the Data Revolution (HDR)
program under Award No. 2118240, ``Imageomics: A New Frontier of Biological
Information Powered by Knowledge-Guided Machine Learning.'' The ICICLE
Institute is a U.S.\ National Science Foundation AI Institute,
``Intelligent Cyber\-infrastructure with Computational Learning in the
Environment,'' under Award No. 2112606. We
thank Grevy's Zebra Trust for the GGR data and the Ohio Supercomputer Center
for compute and storage resources used in this work.

\bibliographystyle{splncs04}
\bibliography{main}

\clearpage
\appendix
\renewcommand{\theHsection}{supp.section.\arabic{section}}
\setcounter{figure}{0}
\setcounter{table}{0}
\renewcommand{\thefigure}{S\arabic{figure}}
\renewcommand{\thetable}{S\arabic{table}}
\renewcommand{\theHfigure}{supp.figure.\arabic{figure}}
\renewcommand{\theHtable}{supp.table.\arabic{table}}
\section{Complete Within-Domain Metrics}
\label{sec:supp_within_domain}

Table~\ref{tab:within_domain_full} gives the accuracy values omitted from the
compact main-paper table together with the corresponding macro-F1 results.

\begin{table}[H]
\centering
\caption{Complete within-domain results corresponding to Table~2. Accuracy
and macro F1 are full-data mean $\pm$ sample standard deviation over five
folds. Classifier (M/U) lists the classifier family selected for masked and
unmasked inputs; $N_{100}$ is the mean full training-pool size. Input identifies the variant used for
$N_{\mathrm{conv}}$, whose F1 is within 0.03 of that curve's full-data F1.
Counts are rounded to the nearest annotation. M = masked, U = unmasked,
WS = whale shark.}
\label{tab:within_domain_full}
\setlength{\tabcolsep}{1.2pt}
\renewcommand{\arraystretch}{0.78}
\scriptsize
\begin{tabular}{@{}llcrrrrrcrr@{}}
\toprule
 & & & & \multicolumn{2}{c}{Masked} & \multicolumn{2}{c}{Unmasked} & & & \\
\cmidrule(lr){5-6}\cmidrule(lr){7-8}
Species & Task & Clf. M/U & $N_{100}$ & Acc & F1 & Acc & F1 & Input & $N_{\mathrm{conv}}$ & F1$_{\mathrm{conv}}$ \\
\midrule
\multicolumn{11}{@{}l}{\textit{Census-annotation classification}} \\
Grevy's zebra & CA & SVM/SVM & 4{,}550 & \mstd{.948}{.010} & \mstd{.946}{.011} & \mstd{.935}{.003} & \mstd{.932}{.004} & M & 228 & .925 \\
Plains zebra  & CA & LR/LR   &   408   & \mstd{.873}{.029} & \mstd{.852}{.030} & \mstd{.817}{.032} & \mstd{.785}{.039} & M & 286 & .833 \\
Masai giraffe & CA & SVM/LR  &   340   & \mstd{.926}{.023} & \mstd{.923}{.024} & \mstd{.882}{.032} & \mstd{.877}{.033} & M & 170 & .908 \\
\midrule
\multicolumn{11}{@{}l}{\textit{Viewpoint classification: terrestrial}} \\
Grevy's zebra & VP & SVM/SVM & 1{,}514 & \mstd{.874}{.008} & \mstd{.860}{.007} & \mstd{.841}{.012} & \mstd{.825}{.011} & M & 453 & .831 \\
Plains zebra  & VP & SVM/LR  &   600   & \mstd{.964}{.010} & \mstd{.946}{.019} & \mstd{.950}{.015} & \mstd{.930}{.019} & M & 239 & .931 \\
Masai giraffe & VP & LR/LR   &   172   & \mstd{.988}{.018} & \mstd{.985}{.025} & \mstd{.957}{.025} & \mstd{.958}{.036} & M & 136$^{*}$ & .963 \\
Nyala         & VP & MLP/MLP & 1{,}320 & \mstd{.997}{.003} & \mstd{.997}{.003} & \mstd{.993}{.005} & \mstd{.993}{.005} & M &  66 & .971 \\
Hyena         & VP & MLP/MLP & 2{,}024 & \mstd{.959}{.008} & \mstd{.865}{.032} & \mstd{.959}{.006} & \mstd{.871}{.030} & M & 808 & .842 \\
Leopard       & VP & MLP/MLP & 3{,}099 & \mstd{.989}{.001} & \mstd{.811}{.030} & \mstd{.988}{.003} & \mstd{.808}{.047} & M & 1{,}240 & .802 \\
\midrule
\multicolumn{11}{@{}l}{\textit{Viewpoint classification: aquatic}} \\
WS (L/R/B)    & VP & MLP/MLP & 5{,}200 & \mstd{.942}{.006} & \mstd{.842}{.013} & \mstd{.945}{.008} & \mstd{.852}{.017} & U & 1{,}560 & .830 \\
WS (L/R)      & VP & MLP/MLP & 4{,}991 & \mstd{.966}{.004} & \mstd{.966}{.004} & \mstd{.969}{.006} & \mstd{.968}{.006} & U & 250 & .941 \\
Sea turtle (group) & VP & SVM/SVM & 3{,}388 & \mstd{.793}{.025} & \mstd{.787}{.029} & \mstd{.824}{.009} & \mstd{.816}{.012} & U & 1{,}355 & .796 \\
Sea turtle (multi) & VP & MLP/MLP & 3{,}241 & \mstd{.806}{.016} & \mstd{.806}{.015} & \mstd{.838}{.012} & \mstd{.838}{.012} & U & 972 & .814 \\
\bottomrule
\end{tabular}

{\scriptsize $^{*}$The Masai giraffe VP estimate has high fold variability;
the complete dataset contains 253 annotations.}
\end{table}

\section{Convergence-Budget Variability}
\label{sec:supp_convergence}

The main paper defines convergence on the mean learning curve. To show how
sensitive the resulting budget is to fold composition, Table~\ref{tab:nconv_foldwise}
also applies the same first-crossing rule separately to each fold, relative to
that fold's F1 at the 100\% training budget. The two summaries need not coincide because
thresholding is nonlinear and some learning curves are non-monotonic.

\begin{table}[H]
\centering
\caption{Convergence fraction for the input variant selected in Table~2.
``Mean curve'' is the fraction used for the reported $N_{\mathrm{conv}}$;
``fold-wise'' is mean $\pm$ sample standard deviation of the five independently
computed crossing fractions. M = masked and U = unmasked.}
\label{tab:nconv_foldwise}
\setlength{\tabcolsep}{5pt}
\renewcommand{\arraystretch}{0.86}
\scriptsize
\begin{tabular}{@{}llccc@{}}
\toprule
Species & Task & Input & Mean curve (\%) & Fold-wise (\%) \\
\midrule
Grevy's zebra & CA & M & 5 & $2.6\pm2.2$ \\
Plains zebra & CA & M & 70 & $40.0\pm29.2$ \\
Masai giraffe & CA & M & 50 & $44.0\pm13.4$ \\
Grevy's zebra & VP & M & 30 & $28.0\pm13.0$ \\
Plains zebra & VP & M & 40 & $34.0\pm21.9$ \\
Masai giraffe & VP & M & 80 & $54.0\pm18.2$ \\
Nyala & VP & M & 5 & $7.0\pm2.7$ \\
Hyena & VP & M & 40 & $36.0\pm15.2$ \\
Leopard & VP & M & 40 & $38.0\pm19.2$ \\
Whale shark (L/R/B) & VP & U & 30 & $36.0\pm25.1$ \\
Whale shark (L/R) & VP & U & 5 & $8.0\pm2.7$ \\
Sea turtle (group) & VP & U & 40 & $38.0\pm4.5$ \\
Sea turtle (multi) & VP & U & 30 & $30.0\pm7.1$ \\
\bottomrule
\end{tabular}
\end{table}

For the method comparison, Table~\ref{tab:nt_foldwise} recomputes the shared
target from each fold's two F1 scores at the 100\% training budget and reports the first sustained
crossing as a percentage of that fold's training pool. This complements the raw
annotation counts shown on the mean curves in
Figs.~\ref{fig:terrestrial_masked_cnn} and~\ref{fig:aquatic_cnn}. It also shows why
individual budget ratios should not be read as uncertainty-free point estimates.

\begin{table}[H]
\centering
\caption{Fold-wise shared-target training fractions (mean $\pm$ sample standard
deviation over five folds). Terrestrial comparisons use matched masked inputs;
aquatic comparisons use matched unmasked inputs.}
\label{tab:nt_foldwise}
\setlength{\tabcolsep}{5pt}
\renewcommand{\arraystretch}{0.86}
\scriptsize
\begin{tabular}{@{}llrr@{}}
\toprule
Species & Task & Ours (\%) & CNN (\%) \\
\midrule
\multicolumn{4}{@{}l}{\textit{Terrestrial, masked input}} \\
Grevy's zebra & CA & $3.6\pm4.0$ & $7.0\pm2.7$ \\
Plains zebra & CA & $13.0\pm9.7$ & $70.0\pm15.8$ \\
Masai giraffe & CA & $14.0\pm5.5$ & $76.0\pm25.1$ \\
Grevy's zebra & VP & $22.0\pm11.0$ & $32.0\pm13.0$ \\
Plains zebra & VP & $22.0\pm8.4$ & $40.0\pm29.2$ \\
Masai giraffe & VP & $36.0\pm21.9$ & $86.0\pm21.9$ \\
Nyala & VP & $7.0\pm2.7$ & $16.0\pm5.5$ \\
Hyena & VP & $46.0\pm21.9$ & $34.0\pm27.9$ \\
Leopard & VP & $50.0\pm18.7$ & $64.0\pm31.3$ \\
\midrule
\multicolumn{4}{@{}l}{\textit{Aquatic, unmasked input}} \\
Whale shark (L/R/B) & VP & $36.0\pm25.1$ & $28.0\pm17.9$ \\
Whale shark (L/R) & VP & $8.0\pm2.7$ & $10.0\pm0.0$ \\
Sea turtle (group) & VP & $44.0\pm16.7$ & $44.0\pm26.1$ \\
Sea turtle (multi) & VP & $30.0\pm7.1$ & $48.0\pm13.0$ \\
\bottomrule
\end{tabular}
\end{table}

\section{SAM\,3 Association Coverage}
\label{sec:supp_sam_coverage}

Table~\ref{tab:sam_coverage} audits the preprocessing stage before any
classification split is formed. Coverage is the proportion of labelled boxes
assigned an accepted SAM\,3 detection using Eq.~\ref{eq:mask_overlap}; it is not
pixel-level mask accuracy. Unmatched annotations are excluded from all
classification experiments. GZCD is the clear outlier and contains many images
with multiple animals; distinguishing missed detections from assignment or
mask-boundary failures would require additional segmentation ground truth.

\begin{table}[H]
\centering
\caption{Detection-to-annotation association coverage. Mean $o_{ij}$ is computed
over accepted pairs. The GZGC extraction contains separate plains-zebra and
Masai-giraffe prompts.}
\label{tab:sam_coverage}
\setlength{\tabcolsep}{5pt}
\renewcommand{\arraystretch}{0.86}
\scriptsize
\begin{tabular}{@{}lrrrrr@{}}
\toprule
Dataset / species & Labelled & Matched & Unmatched & Coverage (\%) & Mean $o_{ij}$ \\
\midrule
GZCD / Grevy's zebra & 14{,}102 & 8{,}029 & 6{,}073 & 56.9 & .979 \\
GZGC / plains zebra & 6{,}286 & 6{,}262 & 24 & 99.6 & .974 \\
GZGC / Masai giraffe & 639 & 630 & 9 & 98.6 & .980 \\
NyalaData & 1{,}942 & 1{,}942 & 0 & 100.0 & 1.000 \\
HyenaID2022 & 3{,}129 & 2{,}977 & 152 & 95.1 & .990 \\
LeopardID2022 & 4{,}564 & 4{,}558 & 6 & 99.9 & .987 \\
WhaleSharkID & 7{,}693 & 7{,}648 & 45 & 99.4 & .992 \\
SeaTurtleID2022 & 8{,}526 & 8{,}363 & 163 & 98.1 & .907 \\
\bottomrule
\end{tabular}
\end{table}

Processing all SeaTurtleID2022 images once to obtain masked and unmasked
embeddings took 2:43:08 on one NVIDIA A100, or 1.15 seconds per image for both
input variants. The job requested eight CPU cores and reached approximately
8.2~GiB peak host memory. This end-to-end preprocessing benchmark includes model
loading, SAM\,3 detection and association, and DINOv3 feature extraction.

\section{Additional Terrestrial CNN Comparison}
\label{sec:supp_terrestrial_cnn}

\begin{figure}[htb!]
\centering
\includegraphics[width=\textwidth]{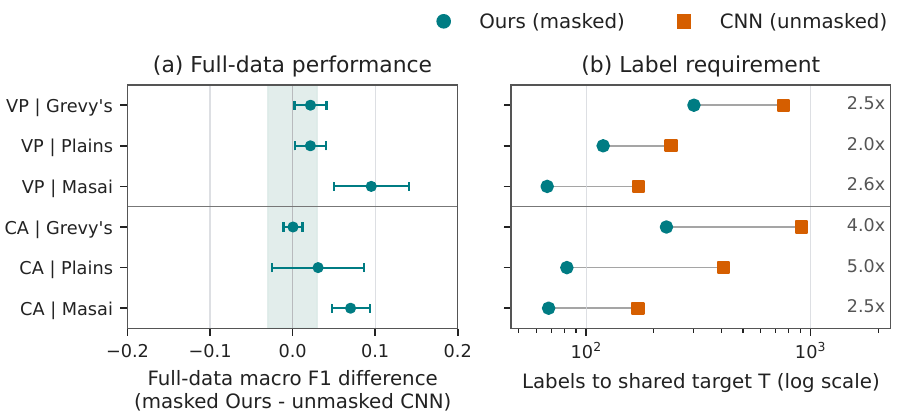}
\caption{Ours (masked) versus the conventional unmasked CNN for the six
Grevy's zebra, plains zebra, and Masai giraffe tasks. \textit{(a)} Full-data
macro-F1 difference, with error bars showing $\pm$ one standard deviation of
the paired fold differences; the shaded region spans $\pm0.03$.
\textit{(b)} Annotation counts required to reach the shared target on a
logarithmic axis; labels at right give the CNN/Ours ratio.}
\label{fig:terrestrial_deployment_supp}
\end{figure}

Figure~\ref{fig:terrestrial_deployment_supp} compares the frozen-DINOv3
classifiers using masked inputs with conventional CNN fine-tuning on unmasked
crops. This is a system-level comparison because both the model family and input preprocessing
change; the matched-masked comparison in the main paper isolates the model
family under identical inputs.

\section{Aquatic CNN Learning Curves}
\label{sec:supp_aquatic_cnn}

\begin{figure}[htb!]
\centering
\includegraphics[width=\textwidth]{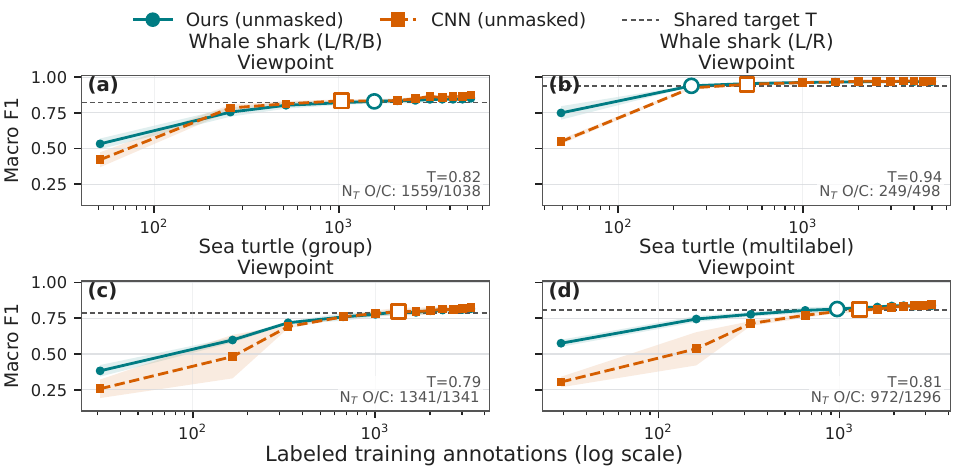}
\caption{Aquatic learning curves with unmasked inputs. Ours and the
ImageNet-pretrained EfficientNet-B4 baseline use the same matched annotations
and unmasked crops. Curves show mean macro F1 $\pm$ one standard
deviation over five matched folds. The dashed line is the shared target;
hollow markers show the first sustained crossing, and $N_T$ gives the
Ours/CNN annotation counts.}
\label{fig:aquatic_cnn}
\end{figure}

Figure~\ref{fig:aquatic_cnn} gives the learning curves for all four aquatic
settings summarised in Sec.~\ref{sec:results}. Both methods use unmasked crops
because they produce higher F1 for the frozen-embedding approach in all four
settings.

\clearpage
\section{Cross-Domain Transfer Protocol}
\label{sec:supp_cross_domain}

Masked and unmasked transfer are evaluated separately. For each input variant,
we select the classifier family with the highest mean source-domain outer-fold
F1 at the 100\% training budget. Within each source fold, a feature standardizer
and classifier are fitted on source embeddings and applied unchanged to target
embeddings with the corresponding preprocessing. We average the five sets of
target class probabilities. Table~\ref{tab:cross_domain_heads} lists the
selected classifier families.

\begin{table}[htb]
\centering
\caption{Classifier families used for matched zero-shot transfer. M = masked,
U = unmasked, LR = Logistic Regression.}
\label{tab:cross_domain_heads}
\setlength{\tabcolsep}{6pt}
\renewcommand{\arraystretch}{0.9}
\small
\begin{tabular}{@{}lcc@{}}
\toprule
Transfer setting & M classifier & U classifier \\
\midrule
GZCD$\rightarrow$GGR2024 CA & SVM & SVM \\
\gls{GZGC}$\rightarrow$StripeSpotter VP & SVM & LR \\
GZCD$\rightarrow$StripeSpotter VP & SVM & SVM \\
\bottomrule
\end{tabular}
\end{table}

Target labels are used only to compute the reported metrics; they do not select
classifier families, fit feature standardizers, refit classifiers, or tune
predictions. Each zero-shot entry in Table~\ref{tab:cross_domain} is therefore
one score over the complete target dataset from a five-model source ensemble,
not a five-fold target-domain mean. The
GGR2024 target-trained reference is evaluated separately by five-fold
cross-validation and is not a zero-shot result.

Uncertainty in the F1 difference between matched pipelines is estimated from
20{,}000 paired percentile bootstrap replicates (seed 42). GGR2024 target images are
resampled within county, while StripeSpotter animal identities are resampled.
The resulting 95\% intervals for masked minus unmasked F1 are
$[0.007,0.052]$ for GZCD$\rightarrow$GGR2024,
$[-0.001,0.019]$ for \gls{GZGC}$\rightarrow$StripeSpotter, and
$[0.191,0.333]$ for GZCD$\rightarrow$StripeSpotter. These intervals quantify
target-sampling uncertainty conditional on the fitted source ensembles; they do
not include source-training uncertainty.

For the masked GZCD$\rightarrow$GGR2024 pipeline, accuracy is 0.946 in the
source county of Meru and 0.849--0.864 across Laikipia, Isiolo, Marsabit, and
Samburu. Of 436 \gls{CA}-positive annotations, 14 are missed (3.2\%); of 359
\gls{CA}-negative annotations, 90 are retained as positives (25.1\%). This
error profile gives high recall to \gls{CA}-positive annotations.

\end{document}